\documentclass[runningheads]{llncs}
\usepackage[T1]{fontenc}
\usepackage[dvipdfmx]{graphicx}
\usepackage{amsmath}
\usepackage{subcaption}
\usepackage{algorithm}
\usepackage{algpseudocode}
\usepackage{newtxtext, newtxmath}
\usepackage{framed}
\usepackage{tabularx}
\usepackage{multirow, makecell, caption}

\begin{document}
\title{An Algorithm of Set-Based Differential Evolution for Discrete Optimization Problem}
\author{Michiharu Maeda\inst{1}%
\and Yuta Chikuba\inst{1}% 
}
\authorrunning{M. Maeda and Y. Chikuba}
\institute{Department of Computer Science and Enginnering,Fukuoka Institute of Technology, 3-30-1 Wajirohigashi, Higashi-ku, Fukuoka, Fukuoka 811-0295, Japan\\
\email{maeda@fit.ac.jp}\\}
\maketitle              % typeset the header of the contribution
\begingroup
\renewcommand\thefootnote{}%
\footnote{\noindent
This is a post-peer-review, pre-copyedit version of a paper published in
\textit{Data Mining and Big Data (DMBD 2022)}, Communications in Computer and Information Science,
vol.~1745, pp.~105--117, Springer, Singapore.
The final authenticated version is available online at:
\url{https://doi.org/10.1007/978-981-19-8991-9$\_$9}}
\addtocounter{footnote}{-1}%
\endgroup
\begin{abstract}
    This paper presents an algorithm of set-based differential evolution for discrete optimization problem.
    Differential evolution has been hitherto studied for continuous optimization problem.
    Extending approaches in continuous space to these in discrete space with set-based representation schemes,
    differential evolution can adopt to discrete optimization problem.
    A candidate solution is defined by a crisp set and all arithmetic operations in mutation are redefined by new operators.
    The mutation operator of our algorithm adds two different solutions selected randomly to the current solution and our algorithm constructs the solution probabilistically.
    In order to evaluate the validity of our algorithm, we examine numerical experiments compared to existing algorithms. 

\end{abstract}
\section{Introduction}
For optimization problem, it is generally difficult to find an optimal solution and it takes a huge amount of time to solve the problem.
In this situation, metaheuristics have focused attention for solving optimization problems [1].
Metaheuristics involve, for example, genetic algorithm (GA) [2] that imitates the evolutionary process of biology,
ant colony optimization (ACO) [3] that does the foraging behavior of ants, 
particle swarm optimization (PSO) [4] which imitates the simple social model such as birds flocking and fish schooling, and
differential evolution (DE) [5] that has the mutation, crossover, selection in evolutionary computation.
For optimization problem, there are continuous optimization problem in continuous space and discrete optimization problem in discrete space.
Typical examples of optimization problems in discrete space include traveling salesman problem [6], which searches for the shortest possible route that one visits each given city once and returns to the start city.
Though the traditional PSO which particles have a position and velocity is designed to work only in continuous space, discrete particle swarm optimization (DPSO) [7] operates in binary space by using sigmoid function.
Memory binary particle swarm optimization (MBPSO) [8] based on DPSO decides the position according to the previous position, and its mechanism is simple and effective.
Set-based comprehensive learning and particle swarm optimization (SCLPSO) [9] is based on a set-based representation scheme.
SCLPSO can solve discrete optimization problems with high quality and is successfully applied to large-scale problems.
For knapsack problem, set-based particle swarm optimization with status memory has been suggested and shown significant results [10].
For an attempt to traveling salesman problem, set-based comprehensive learning and particle swarm optimization with memory has been discussed [11], [12].

In this paper, an algorithm of set-based differential evolution is presented for discrete optimization problem.
Our algorithm has a set-based representation scheme and extends the application of differential evolution to discrete optimization problem. 
For applying differential evolution of continuous problems to discrete problems, a candidate solution is defined on a crisp set 
and all arithmetic operators in mutation are redefined by new operators.
We modify the procedure that the mutation and the population sets generate the trial set satisfied constraints of traveling salesman problem.
Experimental results are compared our algorithm to Max-min ant system (MMAS) that improved ACO [13], MBPSO and SCLPSO for traveling salesman problem.
\section{Preliminary}
\subsection{Particle Swarm Optimization}
Particle swarm optimization (PSO) is an optimization approach that achieves the social model of birds flocking and fish schooling. 
$N_{p}$ particles cooperate to search for the global optimum in $D$-dimensional space.
Each particle $i (i = 1,2,...,N_{p})$ has position $X_{i}(x^{1}_{i}, x^{2}_{i},...,x^{D}_{i})$ and velocity $V_{i}(v^{1}_{i}, v^{2}_{i},...,v^{D}_{i})$ which are a candidate solution and a vector constructed by the current position and the best position, respectively.
Each particle stores the base position previously encountered by itself and the best position of all particles.
The traditional PSO algorithm is only operated in continuous space. 
Updating rule of a velocity and position of the $i$-th particle are defined as follows:
\begin{gather}
    v^{j}_{i}  = wv^{j}_{i} + c_{1} r_{1} (P^{j}_{i} - x^{j}_{i}) + c_{2} r_{2} (G^{j} - x^{j}_{i}) \\
    x^{j}_{i} = x^{j}_{i} + v^{j}_{i} 
\end{gather}
where $P_{i}(P^{1}_{i},P^{2}_{i},...,P^{D}_{i})$ is the best-so-far solution obtained by the $i$-th particle and 
$G(G^{1},G^{2},...,G^{D})$ is the best solution yielded by the whole swarm. $w$, $c_{1}$, and $c_{2}$ are positive coefficients,
$r_{1}$ and $r_{2}$ are random uniform values in $[0.0,1.0]$, and $j(j=1,2,...,D)$ represents the $j$-th dimension. 
\subsection{Set-Based Particle Swarm Optimization}
PSO extends to set-based particle swarm optimization (SPSO) for solving combinatorial optimization problem in discrete space.
SPSO adopts a set-based representation scheme and redefines a position and velocity and all arithmetic operators for the discrete space by new operators and procedures.

\subsubsection{A. Representation Scheme} \mbox{}\\
For combinatorial optimization problem, a universal set and a candidate solution in SPSO are described in the following characteristics.

\begin{quote}
    \begin{itemize}
        \item  Universal set $E$ can be divided into $D$ dimensions,
               $E = E^{1} \cup E^{2} \cup ... \cup E^{D}$ is a set corresponding to the $j$-th dimension of the searching space.  
               In traveling salesman problem, universal set $E$ is composed of all arcs connecting every two cities, and the $j$-th dimension of
               the searching space $E$ is the set of arcs that connects with node $j$.
        \item  Candidate solution $X$ corresponds to a subset of $E$, where $X = X^{1} \cup X^{2} \cup ... \cup X^{D}$ is a crisp set with two arcs. 
               $X$ is a feasible solution only if $X$ satisfies constraints $\Omega$.
    \end{itemize}
\end{quote}

According to the above description, a candidate solution is converted into a solution that optimizes the objective function.
Fig.1 shows an example of 4 cities in symmetric traveling salesman problem. Each arc $(k,l)$ can be viewed as an element, and $(k,l) \in E^{k}$ between node $k$ and $l$ are assigned length $d_{kl}$.
Note that arc $(k,l)$ is equal to arc $(l,k)$. 

\begin{figure}[htbp]
   \begin{tabular}{cc}
    \begin{minipage}[h]{0.475\linewidth}
      \centering
      \includegraphics[keepaspectratio, scale=0.25]{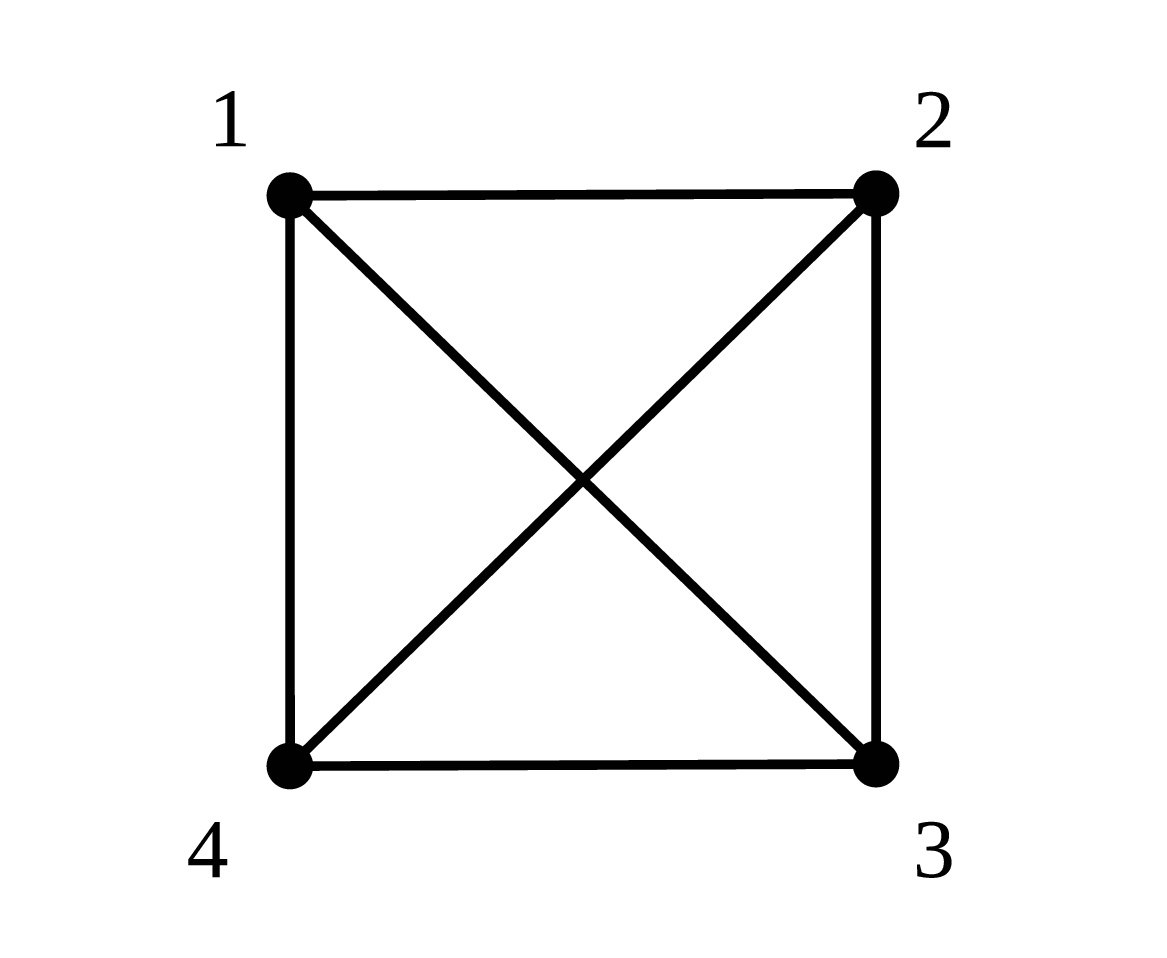}
      \subcaption{$E$}
    \end{minipage} &
    \begin{minipage}[h]{0.475\linewidth}
      \centering
      \includegraphics[keepaspectratio,scale=0.25]{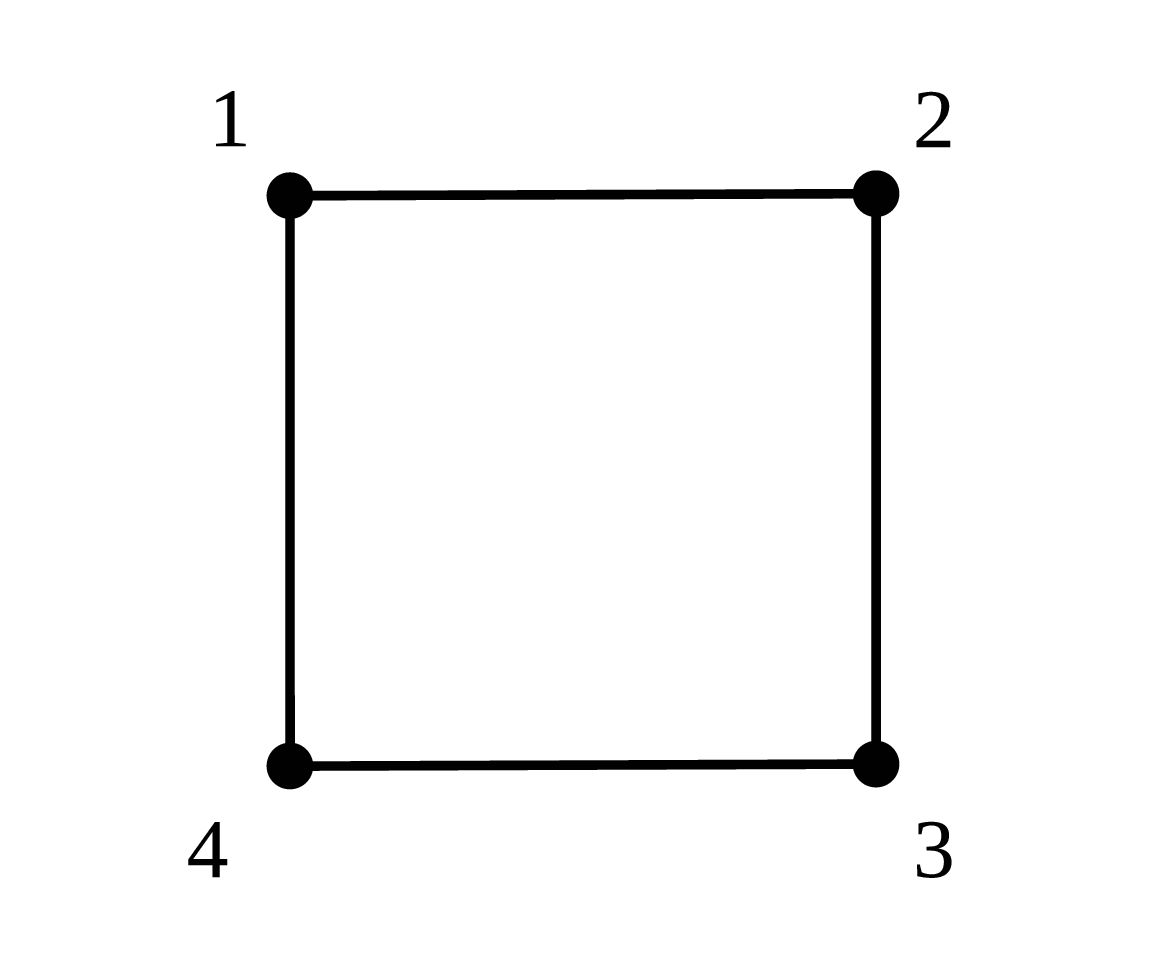}
      \subcaption{$X$}
    \end{minipage}
   \end{tabular}
   \caption{Example of the representation scheme for the symmetric traveling salesman problem}
\end{figure}

In Fig.1(a), there exists $E = \{(1,2),(1,3),(1,4),(2,3),(2,4),(3,4)\}$.
For example, $E^{1} = \{(1,2),(1,3),(1,4)\}$ has only arcs connected to node 1.
In Fig.1(b), $X = \{(1,2),(1,4),(2,3),(3,4)\}$ forms a circuit of the graph.
In this solution, $X^{1} = \{(1,2),(1,4)\}$ has two arcs connected to node 1.
Similarly, each dimension $E^{j}$ and $X^{j}$ have arcs connecting to node $j$.

\subsubsection{B. Procedure of the Algorithm} \mbox{}\\
In SPSO, the position is defined as the candidate solution for discrete optimization problems, 
and the velocity is defined as a set with possibilities as follows:
\begin{equation}
    V^{j}_{i} = \{e/p(e) ~|~ e \in E^{j} \}
\end{equation}
where $V^{j}_{i}$ is the set with possibility of the $j$-th dimension of the $i$-th particle.
$V^{j}_{i}$ has possibility $p(e) \in [0.0,1.0]$ of each element $e \in E$. 

SPSO generates solutions that are similar to the current solutions. 
If the swarm size is small, the algorithm is more likely to be trapped in local optima.
To avoid this situation, SCLPSO uses the velocity updating of comprehensive learning PSO (CLPSO) [14].
The velocity updating rule denotes as follows:
\begin{equation}
    V^{j}_{i} = w V^{j}_{i} + cr^{j}({P_{best}}^{j}_{f_{i}(j)} - X^{j}_{i})
\end{equation}
where $X^{j}_{i}$ is position of the $j$-th dimension of the $i$-th particle.  The position is given by a crisp set.
$c$ and $w$ are positive coefficients, $r^{j}$ is random uniform values in $[0.0,1.0]$. 
${P_{best}}^{j}_{f_{i}(j)}$ is the best solution of the $j$-th dimension of the $i$-th particle. 
$f_{i}(j)$ is given as the following description [14]. First, a uniform random value $R$ in $[0.0,1.0]$ is generated.
If $R$ is larger than a parameter with the $i$-th particle, $f_{i}(j)$ is substituted into $i$ 
otherwise the algorithm applies position of particle of high fitness to two randomly selected particles.

After updating the velocity, particle $i$ use the updated velocity $V_{i}$ to adjust its current position $X_{i}$ and builds a new position.
Unlike in continuous space, positions in discrete space must satisfy constrains. 
Particle $i$ updates its position according to the new position updating procedure in [9].
\subsection{Differential Evolution}
Differential evolution (DE) is a population-based stochastic technique of evolutionary computation.
The characteristic of DE is simple and easy to implement without complicated computations.
DE uses the difference vector of randomly selected two different vectors in the population.
In DE, an individual $x$ is $D$-dimensional real-valued parameter vector $x_{i} = [x^{1}_{i},x^{2}_{i},...,x^{D}_{i}]$ in the population of $N_{p}$.
\subsubsection{A. Mutation} \mbox{}\\
There are some kinds of mutation strategies in DE. For example, DE/rand/1 strategy is selected, a mutant vector $v_{i} = [v^{1}_{i},v^{2}_{i},...,v^{D}_{i}]$ is generated by the mutation operator as follows:
\begin{equation}
    v^{j}_{i} = x^{j}_{r_{1}} + F \cdot (x^{j}_{r_{2}} - x^{j}_{r_{3}})
\end{equation}
where $x_{r_{1}}$, $x_{r_{2}}$ and $x_{r_{3}}$ indicate different three individuals in the population.
Random numbers $r_{1},r_{2},r_{3}\in{1,2,...,N_{p}}$ which are $i \neq r_{1} \neq r_{2} \neq r_{3}$.
$x^{j}_{r_{1}}$ is called the parent vectors, and $(x^{j}_{r_{2}} - x^{j}_{r_{3}})$ is called the differential vector.
$F$ is a positive control parameter used to scale the differential vector.
\subsubsection{B. Crossover} \mbox{}\\
The crossover operator implements a recombination of the mutant vector and the parent vector to produce the trial vector 
$u_{i} = [u^{1}_{i},u^{2}_{i},...,u^{D}_{i}]$. The crossover operator is defined as follows:
\begin{equation}
    u^{j}_i = 
    \left\{
    \begin{array}{ll}
      v^{j}_{i} & ~\mathrm{if}(\mathrm{rand}^{j}[0.0,1.0] \leq C_{r} ~\mathrm{or}~ j = j_{rand}) \\
      x^{j}_{i} & ~\mathrm{otherwise}
    \end{array}
    \right. 
  \end{equation}
where $C_{r}\in[0.0,1.0]$ is the crossover rate and appears as a control parameter of DE.
$\mathrm{rand}^{j}\in[0.0,1.0]$ is a random number and $j_{rand}\in[1,2,...,D]$ is a randomly chosen index that ensures $u_{i}$ gets at least one parameter in $v_{i}$.
\subsubsection{C. Selection} \mbox{}\\
The selection operator is used to select the next population $x^{new}$ between the trial vector and the target vector.
The selection operator is defined as follows:
\begin{equation}
  x^{new}_{i} = 
  \left\{
  \begin{array}{ll}
    u_{i} & ~\mathrm{if}(f(u_{i}) \leq f(x_{i})) \\
    x_{i} & ~\mathrm{otherwise}
  \end{array}
  \right. 
\end{equation}
where $f()$ is the fitness function for minim solution. 

\section{Set-Based Differential Evolution} 
In this section, we present an algorithm of set-based differential evolution (SBDE). 
In this study, a new mutation operator is defined to enable DE to complete the transformation and
DE extends to SBDE for solving combinatorial optimization problem in discrete space.
Individual $x_{i}(i = 1,2,...,N_{p})$ that is the candidate solution is a crisp set.
Arithmetic operators for mutation and the procedure are redefined by new operators and procedure.
The structure of SBDE is similar to the original DE, which is shown in Algorithm 1.

\begin{algorithm}[htbp]
  \begin{algorithmic}{}
      \Procedure{SBDE}{}
        \State{Initialization:}
        \State{\ \ \ \ Set paramters.}
        \State{\ \ \ \ Generate solutions $x_{i} (i = 1,2,...,N_{p})$, randomly.}
        \State{\ \ \ \ Select solutions in order of the nearest city.}
        \While{terminal condition not met}
          \For{each individual $x_{i} (i = 1,2,...,N_{p})$}
            \State{Mutation;}
            \State{Crossover;}
            \State{Selection;}
          \EndFor
        \EndWhile
      \EndProcedure
  \end{algorithmic}
  \caption{Pseudo-code for SBDE}
\end{algorithm}

In SBDE, for accelerating the search speed, $N_{p}$ initial solutions are constructed randomly and selected in order of the nearest city. 
We start searching iteratively and optimize solutions by repeating iteration, mutation, crossover, and selection every iteration.

\subsubsection{A. Mutation} \mbox{}\\
In SBDE, the mutation operator generates the mutant set $v_{i} = v^{1}_{i} \cup v^{2}_{i} \cup ... \cup v^{D}_{i}$.
The mutation operator of SBDE is defined as follow:
\begin{equation}
  v^{j}_{i} = 
  \left\{
  \begin{array}{ll}
    (x^{j}_{r_{2}} - x^{j}_{r_{3}}) & ~\mathrm{if}(\mathrm{rand}^{j}[0.0,1.0] \leq F) \\
    x^{j}_{r_{1}} & ~\mathrm{otherwise}
  \end{array}
  \right. 
\end{equation}
where where $x_{r_{1}}$, $x_{r_{2}}$ and $x_{r_{3}}$ indicate different three individual sets in the population.
$F$ is a positive control parameter to scale the differential set.
The redefined arithmetic operators in eq.(8) are described below. 
\paragraph{Individual set - Individual set:}
The minus operator between two crisp sets A and B is defined as follows:
\begin{equation}
  (A - B) = \{ e~|~e \in A ~\mathrm{and}~ e \notin B\}.
\end{equation}
For example, if $A=\{(1,2),(1,4),(2,3),(3,4)\}$ and $B=\{(1,3),(1,4),(2,3),(2,4)\}$, then we obtain $A-B = \{(1,2),(3,4)\}$.
Differential set ($A-B$) is to find elements including $A$ but not $B$.
\paragraph{mutation set:}
This operator inherits a differential set or an individual set according to parameter $F$ for each dimension.
We defined this operator that generates a mutation set as follows:
\begin{equation}
  v^{j} = 
  \left\{
  \begin{array}{ll}
    S^{j} & ~\mathrm{if}(\mathrm{rand}^{j}[0.0,1.0] < F) \\
    x^{j} & ~\mathrm{otherwise}
  \end{array}
  \right. 
\end{equation}
where $F \in [0.0,1.0]$. $S^{j}$ is the $j$-th dimension of the differential set.
For example, $S^{1} = \{(1,2)\}$, $x^{1} = \{(1,3), (1,4)\}$, $F$ is set as 0.5, $\mathrm{rand}[0.0,1.0] = 0.3$. In this case, $v^{1} = \{(1,2)\}$. But if $\mathrm{rand}[0.0,1.0] = 0.7$, the result will be $v^{1} = \{(1,3), (1,4)\}$.
The mutation set is generated based on the above two operations.

To help us understanding, the candidate solutions in the case of 4 cities are shown in Fig.2.
In this case, we obtain a differential set $(x_{r_{2}} - x_{r_{3}}) = S = \{(1,2), (3,4)\}$.
In addition, for example, $F$ is set as 0.5. If $\mathrm{rand}^{1}[0.0,1.0] = 0.7 > F$, $\mathrm{rand}^{2}[0.0,1.0] = 0.2 < F$, $\mathrm{rand}^{3}[0.0,1.0] = 0.9 > F$, and $\mathrm{rand}^{4}[0.0,1.0] = 0.4 < F$,
then we obtain $v^{1} = X^{1}_{1} =  \{(1,2), (1,4)\}$, $v^{2} = S^{2} =  \{(1,2)\}$, $v^{3} = X^{3}_{1} =  \{(2,3), (3,4)\}$, $v^{4} = S^{4} =  \{(3,4)\}$.
Finally, we obtain the mutation set $v = \{(1,2), (2,3), (3,4)\}$.
\begin{figure}[htbp]
  \begin{tabular}{ccc}
   \begin{minipage}[h]{0.32\linewidth}
     \centering
     \includegraphics[keepaspectratio, scale=0.15]{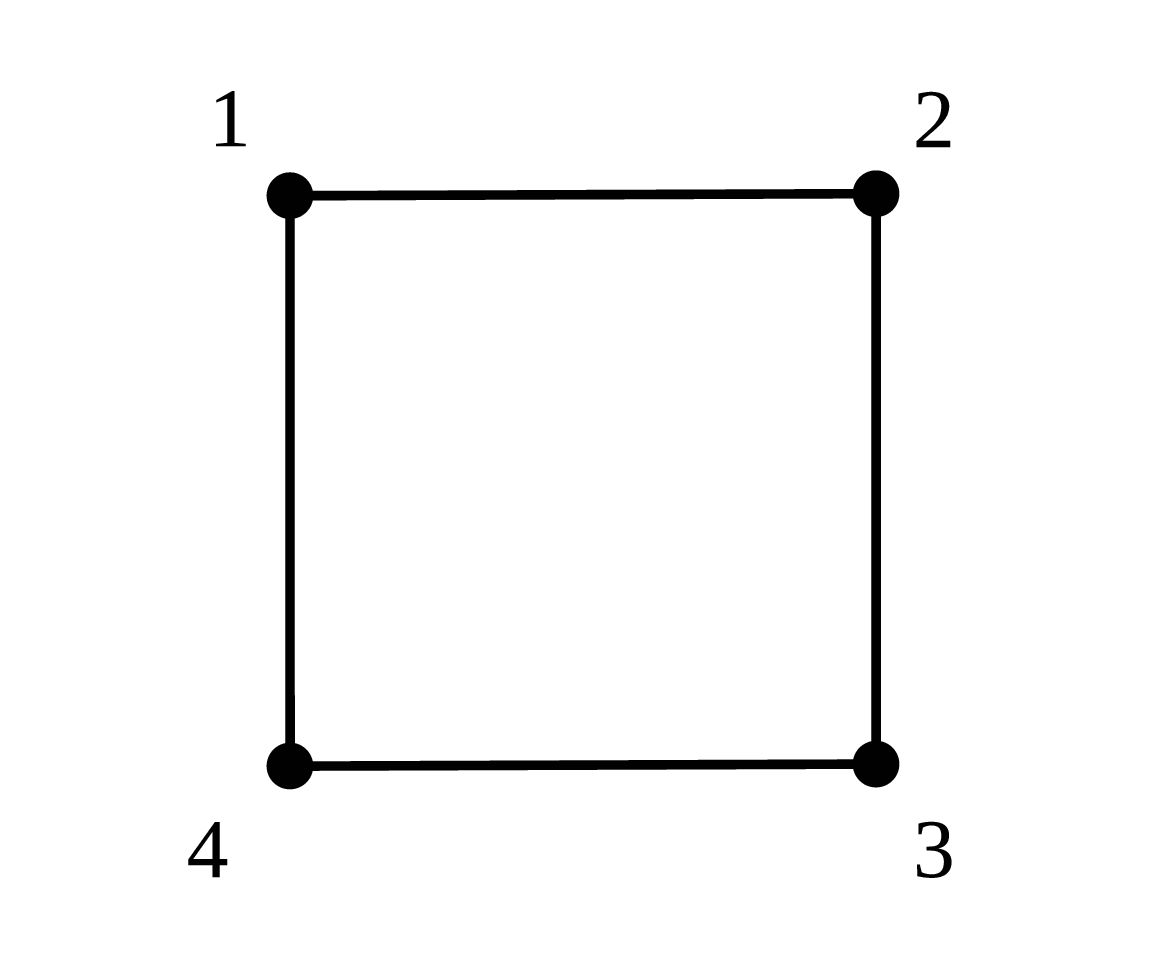}
     \subcaption{$X_{1}$}
   \end{minipage} &
   \begin{minipage}[h]{0.32\linewidth}
     \centering
     \includegraphics[keepaspectratio,scale=0.15]{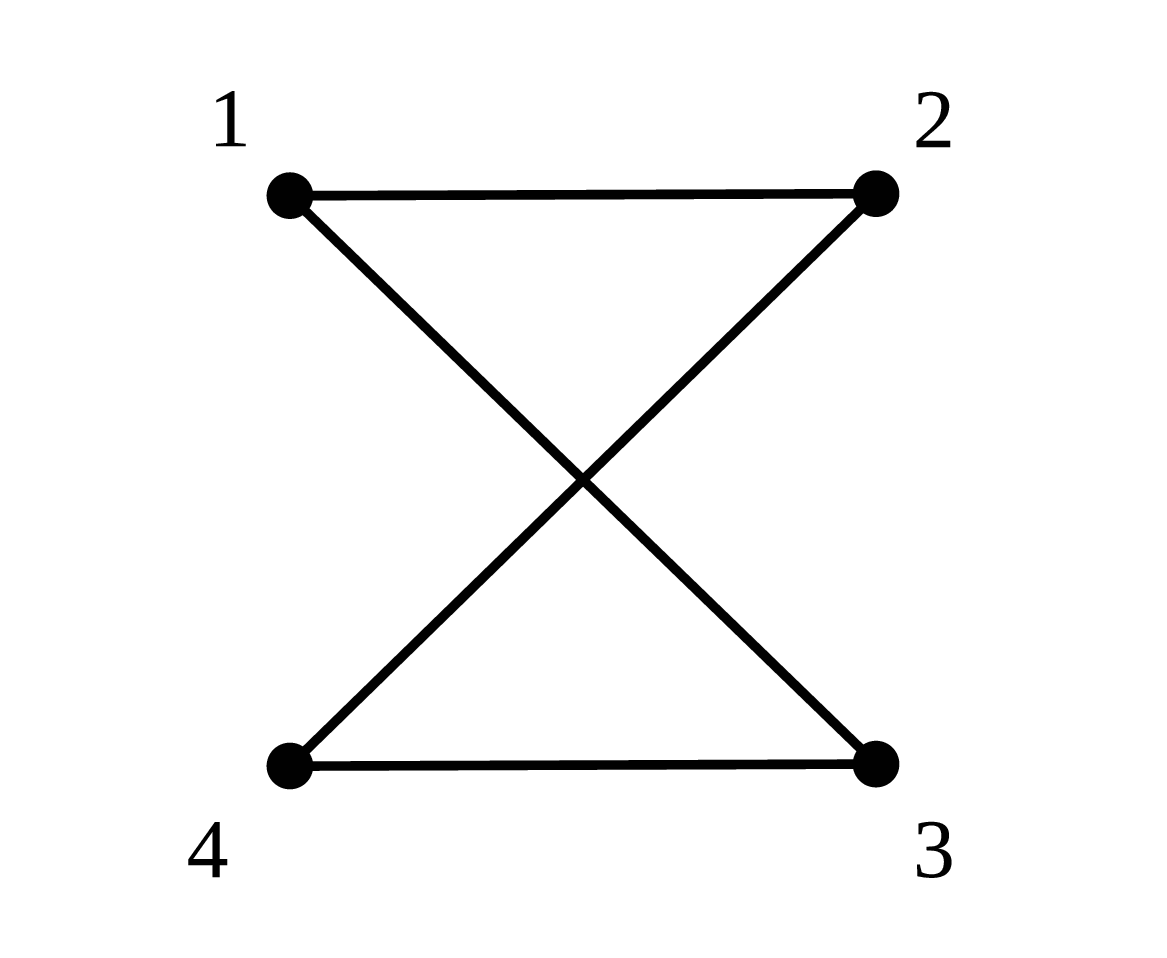}
     \subcaption{$X_{2}$}
   \end{minipage}
   \begin{minipage}[h]{0.32\linewidth}
    \centering
    \includegraphics[keepaspectratio,scale=0.15]{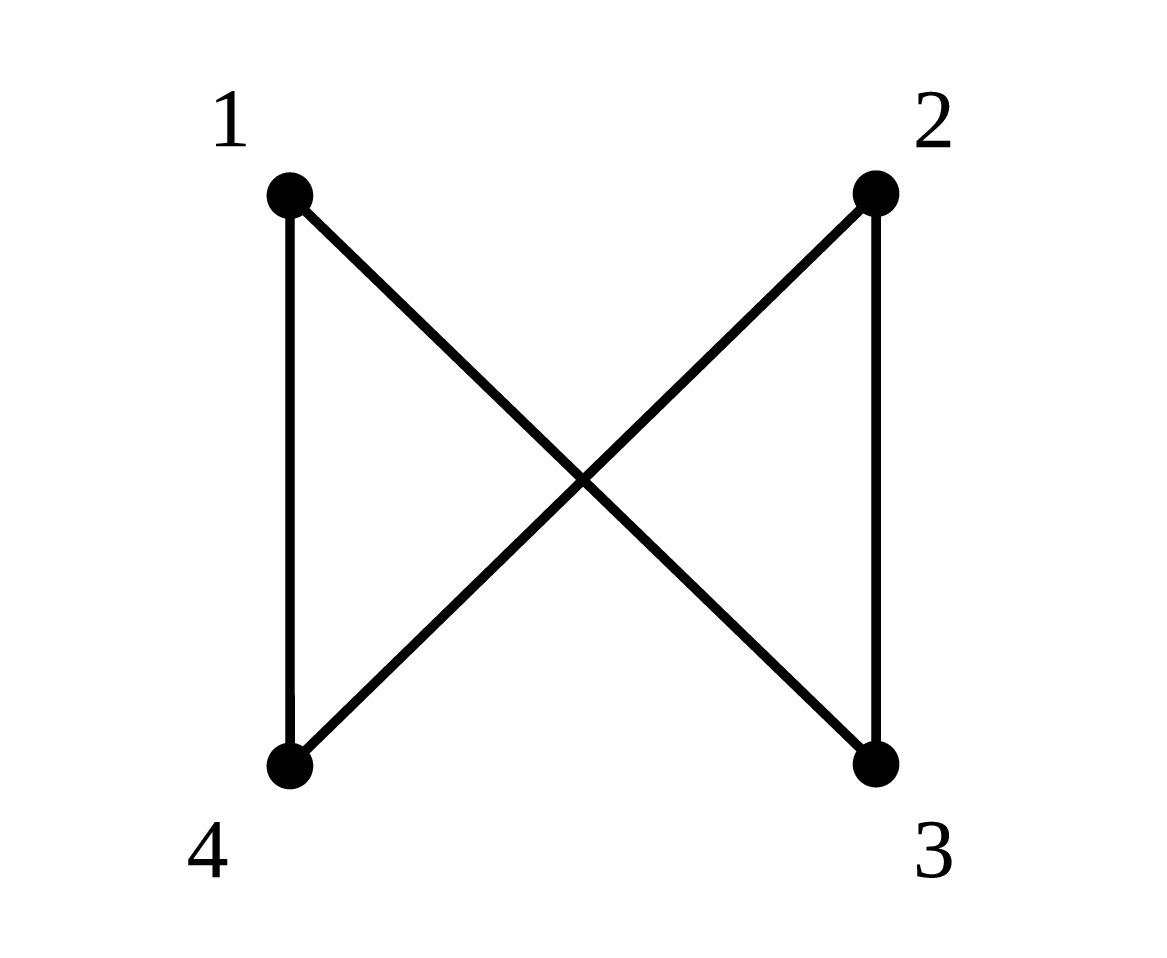}
    \subcaption{$X_{3}$}
  \end{minipage}
  \end{tabular}
  \caption{The candidate solutions in the symmetric TSP with 4 cities}
\end{figure}

\subsubsection{B. Crossover} \mbox{}\\
To enhance the potential diversity of the population, the crossover operator performs after generating the mutation set.
The mutant set exchanges its components with the individual set under the crossover operator to form 
the trial set $u_{i} = u^{1}_{i} \cup u^{2}_{i} \cup ... \cup u^{D}_{i}$, which is also feasible solution.

DE family of algorithms can use two kinds of crossover [15]. In SBDE, we adopt exponential crossover.
The effect of exponential crossover becomes a continuous path of inherited mutation and population sets.
The procedures are shown in Algorithm 2 and Algorithm 3.
In Algorithm 2, trial sets are empty and we first choose two variables $n$ and $L$.
$n$ denotes the starting point of dimension number that the trial set inherits the mutant set.
$L$ denotes the number of components the trial set inherits the mutant set.
We first choose an integer $n$ randomly among the numbers $[1,D]$ and another integer $L$ in the interval $[1,D]$.
After choosing $n$ and $L$, the trial set is obtained as follows: 
\begin{equation}
  u^{j}_{i} = 
  \left\{
  \begin{array}{ll}
    v^{j}_{i} & ~\mathrm{if}(j = {\langle n \rangle}_{D}, {\langle n + 1 \rangle}_{D}, ..., {\langle n + L - 1 \rangle}_{D}) \\
    x^{j}_{i} & ~\mathrm{otherwise}
  \end{array}
  \right. 
\end{equation}
where ${\langle  \rangle}_{D}$ denote a modulo function with modulus $D$. 
The integer $L$ is formed according to the following pseudo-code: \\
$L = 1;\\
 \mathrm{while}(\mathrm{rand}[0.0,1.0] < C_{r} ~\mathrm{and}~ L < D) \{\\
 ~L = L + 1; \\
\} $

$C_{r}$ is the crossover rate.
For each mutant set, $n$ and $L$ must be chosen randomly as shown above. 

\begin{algorithm}[htbp]
  \begin{algorithmic}[]
    \Procedure{crossover($x_{i}$,$v_{i}$)}{}
      \State{$u_{i} = \phi$}
      \State{Choose a random index $n \in [1,D]$;}
      \State{$L = 1;$}
      \While{($\mathrm{rand}[0.0,1.0] < C_{r} ~\mathrm{and}~ L < D$)}
        \State $L = L+1$;
      \EndWhile
      \For{each dimension $j(j=1,2,...,D)$}
        \If{($j = {\langle n \rangle}_{D}, {\langle n + 1 \rangle}_{D}, ..., {\langle n + L - 1 \rangle}_{D}$)}
          \State{construct($u^{j}_{i}$, $v^{j}_{i}$)}
        \Else
        \State{construct($u^{j}_{i}$, $x^{j}_{i}$)}
        \EndIf
      \EndFor
    \EndProcedure
  \end{algorithmic}
\caption{Pseudo-code of crossover procedure.}
\end{algorithm}

Algorithm 2 constructs candidate solutions.
Algorithm 3 shows the procedure for selecting arcs among candidate solutions in Algorithm 2.
For each dimension, $u^{j}_{i}$ first learns elements in $s^{j}$ and adds the candidate set to one element.
In TSP, for example, we can employ the length of each arc as the heuristic information and select the shortest arc in the candidate set.  
If there is no one element in the candidate set, one element is added in the universal set to construct a feasible solution.

For example, we assume that the dimension is 4, and given the mutation set $v_{i} = \{(1,2), (2,3), (3,4) \}$ and the individual set $x_{i} = \{(1,2), (1,3), (2,4), (3,4) \}$.
Here we assume $n=2$, $L=2$. Then we start with the 1-st dimension.
Since $j \neq \{{\langle 2 \rangle}_{4}, {\langle 3 \rangle}_{4}\}$, $u^{1}_{i}$ learns $x^{1}_{i}$ and add the arc (1,2).
Then we turn to the 2-nd dimension. Since $j = \{{\langle 2 \rangle}_{4}, {\langle 3 \rangle}_{4}\}$, $u^{1}_{i}$ learns $v^{1}_{i}$ and add the arc (2,3).
We repeat this procedure to complete the construction of $u_{i}$ that is a feasible solution.

\begin{algorithm}[htbp]
    \begin{algorithmic}[]
      \Procedure{construct($u_{i}$,$s_{i}$)}{}
        \State $Candidate\_Set = \{ e~|~e \in s^{j}_{i} ~\mathrm{and}  ~e ~\mathrm{satisfies} ~\Omega \}$
        \If{${Candidate\_Set}^{j}_{i} \neq \phi $}
        \State select an element in ${Candidate\_Set}^{j}_{i}$ and add it to ${u}^{j}_{i}$;
        \Else 
          \State $Candidate\_Set = \{ e~|~e \in E^{j} ~\mathrm{and}  ~e ~\mathrm{satisfies} ~\Omega \}$
          \If{${Candidate\_Set}^{j}_{i} \neq \phi $}
          \State select an element in ${Candidate\_Set}^{j}_{i}$ and add it to ${u}^{j}_{i}$;
          \EndIf 
        \EndIf
        \EndProcedure
    \end{algorithmic}
  \caption{Pseudo-code of construct procedure.}
\end{algorithm}

\subsubsection{C. Selection} \mbox{}\\
The selection operator is similar to eq.(7). In the selection operator, evaluates the trial set $u_{i}$ and the individual set $x_{i}$ by the fitness
and remains the set with smaller fitness for the next generation, which is expressed as follows.
\begin{equation}
  x^{new}_{i} = 
  \left\{
  \begin{array}{ll}
    u_{i} & ~\mathrm{if}(f(u_{i}) \leq f(x_{i})) \\
    x_{i} & ~\mathrm{otherwise}
  \end{array}
  \right. 
\end{equation}
where $f()$ is the fitness function for minimize optimization. 
\section{Numerical Experiments}
We examine numerical experiments for MMAS, MBPSO, SCLPSO, and our algorithm (SBDE).
Traveling salesman problem instances are eil51, berlin52, st70, eil76, kroA100, eil101, ch130, kroA150, d198 and tsp225 in TSPLIB [16].
We give parameters: the number of cities $D$, population size $N_{p} = 20$, number of maximum iteration $I_{max} = 500D$, generation counter $k \in [1: I_{max}]$, and run times $T = 30$ for each algorithm.
Other parameters are chosen as follows: $\alpha = 1$, $\beta = 2$, and evaporation coefficient $\rho = 0.98$ in MMAS,
weighting constant $c_{1} = c_{2} = 4$ in MBPSO, inertia weight $w = 0.9 - 0.5 * k / I_{max}$ and weight constant $c = 2.0$ in SCLPSO, scale parameter $F = 0.5$ and crossover rate $C_{r} = 0.9$ in SBDE, and
probability generated by a uniform random value $r$ in [0.0, 1.0].

Results are given in Table 1. In the instances with a small of cities for eil76, the fitness difference among the existing algorithms and SBDE is not large.
As the number cities increases, the difference among the average of SBDE and other algorithms becomes larger.
SBDE is only able to find the optimal solution or the best approximate solution for all instances.

\begin{table}[htbp]
  \centering
  \caption{Experimental results.}
  \scalebox{0.8}{
  {\renewcommand\arraystretch{1.5}
  \begin{tabular}{|c|c|c|c|c|c|c|c|c|c|c|c|c|c|} \hline
  \textbf{Instance} & \textbf{Best}  & \multicolumn{3}{c|}{\textbf{MMAS}} & \multicolumn{3}{c|}{\textbf{MBPSO}} & \multicolumn{3}{c|}{\textbf{SCLPSO}} & \multicolumn{3}{c|}{\textbf{SBDE}} \\ \cline{3-14}
                    & \textbf{known} & \textbf{Best} & \textbf{Average} & \textbf{Worst} & \textbf{Best} & \textbf{Average} & \textbf{Worst} & \textbf{Best} & \textbf{Average} & \textbf{Worst} & \textbf{Best} & \textbf{Average} & \textbf{Worst} \\ \hline
  \textbf{eil51}    & 426   & \textbf{426} & 427.93 & 430 & 427 & 427.60 & 429 & \textbf{426} & 426.97 & 428 & \textbf{426} & \textbf{426.93} & \textbf{427}\\ \hline
  \textbf{berlin52} & 7542  & \textbf{7542} & \textbf{7542} & \textbf{7542} & \textbf{7542} & \textbf{7542} & \textbf{7542} & \textbf{7542} & \textbf{7542} & \textbf{7542} & \textbf{7542} & \textbf{7542} & \textbf{7542}\\ \hline
  \textbf{st70}     & 675   & \textbf{675} & 682.30 & 699 & \textbf{675} & 679.23 & 686 & \textbf{675} & 675.40 & \textbf{677} & \textbf{675} & \textbf{675.33} & \textbf{677} \\ \hline
  \textbf{eil76}    & 538   & \textbf{538} & 539.83 & 545 & \textbf{538} & 539.43 & 547 & \textbf{538} & \textbf{538.27} & 542 & \textbf{538} & 538.30 & \textbf{541}\\ \hline
  \textbf{kroA100}  & 21282 & \textbf{21282} & 21429.50& 21783 & \textbf{21282} & 21342.20 & 21396 & \textbf{21282} & 21301.47 & 21468 & \textbf{21282} & \textbf{21287.23} & \textbf{21383} \\ \hline
  \textbf{eil101}   & 629   & 631 & 639.87 & 652 & \textbf{629} & 633.57 & 640 & \textbf{629} & 629.40 & 633 & \textbf{629} & \textbf{629.30} & \textbf{630}\\ \hline
  \textbf{ch130}    & 6110  & 6148 & 6195.73 & 6252 & 6140 & 6191.00 & 6271 & \textbf{6110} & 6146.17 & 6194 & \textbf{6110} & \textbf{6128.53} & \textbf{6159}\\ \hline
  \textbf{kroA150}  & 26524 & 26771 & 27029.70 & 27429 & 26525 & 26730.27 & 27279 & 26579 & 26687.73 & 26894 & \textbf{26524} & \textbf{26563.03} & \textbf{26766}\\ \hline
  \textbf{d198}     & 15780 & 15835 & 15892.53 & 16037 & 15812 & 15905.20 & 16571 & 15789 & 15825.17 & 15919 & \textbf{15782} & \textbf{15793.17} & \textbf{15806}\\ \hline
  \textbf{tsp225}   & 3916  & 3924 & 3958.07 & 3996 & 3925 & 3952.43 & 4024 & 3918 & 3936.17 & 3955 & \textbf{3916} & \textbf{3923.90} & \textbf{3950}\\ \hline
  \end{tabular}
  }
  }
\end{table}

Table 2 is shown the result of wilcoxon signed rank test with a significance level of 5 percent between SBDE and other algorithms in 10 instances.
Three symbols "+, -, =" indicate that SBDE exhibits significantly better, worse than, and equal to the competitor, respectively.
Table 2 shows that there are significant differences in all cases for our algorithm.

\begin{table}[htb]
  \centering
  \caption{Comparison results of SBDE with other algorithms.}
  \label{table 2}
  \begin{tabular*}{40mm}{@{\extracolsep{\fill}}c|ccc} 
    \hline
    \textbf{Algorithms}& $+$ & $=$ & $-$\\ \hline
    \textbf{MMAS} & 8 & 2 & 0\\ \hline
    \textbf{MBPSO} & 8 & 2 & 0\\ \hline
    \textbf{SCLPSO} & 4 & 6 & 0\\ \hline

  \end{tabular*}   
\end{table}

We investigate the convergence speed for each algorithm. Fig.3, 4, 5, and 6 show the convergence speed of each algorithm for eil51, st70, kroA100 and kroA150.
The convergence speeds of SBDE are the fastest compared to that of other algorithms for all instances. 

\begin{figure}[htbp]
  \centering
  \includegraphics[keepaspectratio, scale=0.9]{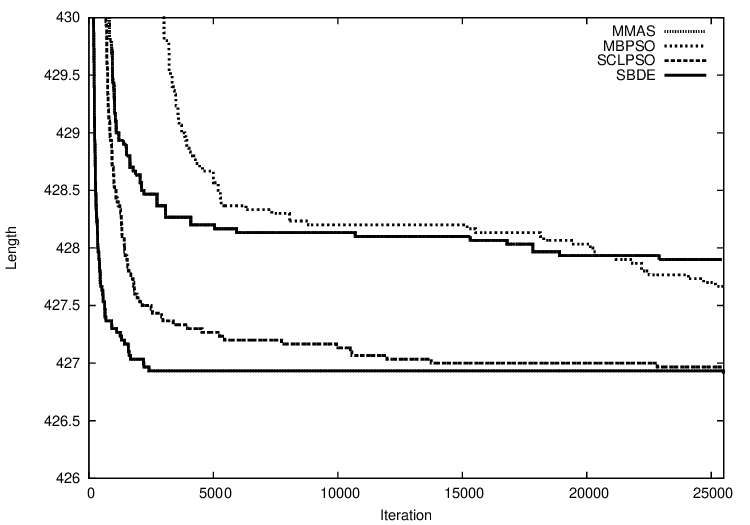}
  \caption{Convergence speed of each algorithm of eil51}
\end{figure}

\begin{figure}[htbp]
  \centering
  \includegraphics[keepaspectratio, scale=0.9]{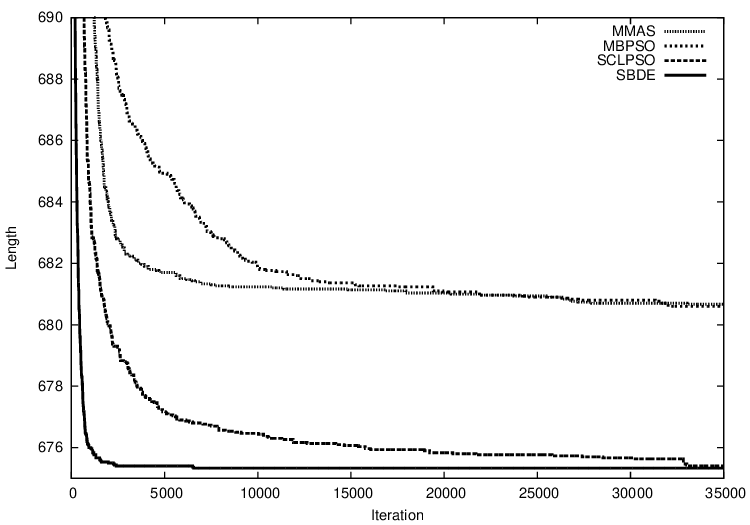}
  \caption{Convergence speed of each algorithm of st70}
\end{figure}

\begin{figure}[htbp]
  \centering
  \includegraphics[keepaspectratio, scale=0.9]{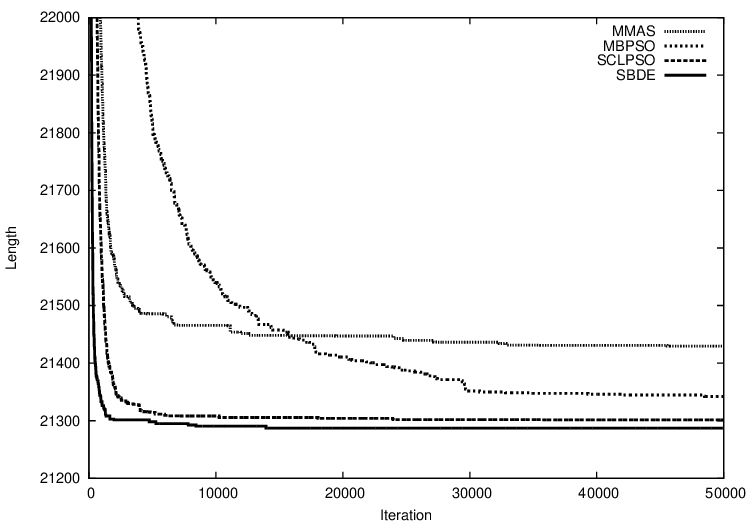}
  \caption{Convergence speed of each algorithm of kroA100}
\end{figure}

\begin{figure}[htbp]
  \centering
  \includegraphics[keepaspectratio, scale=0.9]{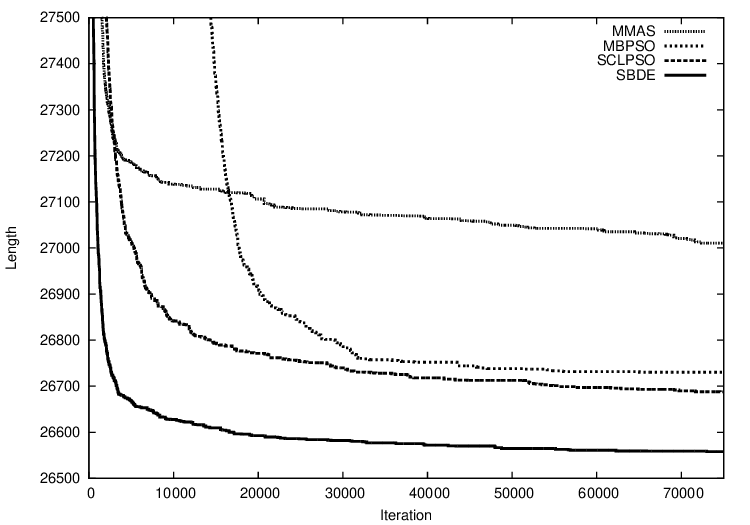}
  \caption{Convergence speed of each algorithm of kroA150}
\end{figure}

\section{Conclusions}
We have presented an algorithm of set-based differential evolution for discrete optimization problem.
Our algorithm had a set-based representation scheme for discrete optimization problem. 
For applying differential evolution of continuous problems to discrete problems, a candidate solution was defined on a crisp set 
and all arithmetic operators in mutation were redefined by new operators.
Our algorithm showed the effectiveness through numerical experiments compared to the existing algorithms.
For the future work, we will study theoretical considerations.


\end{document}